%% file: report.tex
\documentclass[11pt,a4paper]{article}
\usepackage[hyperref]{acl2020}
\usepackage{booktabs}
\usepackage{graphicx}
\usepackage{times}
\usepackage{latexsym}
\usepackage{amsmath}
\usepackage{amssymb}   

\usepackage{microtype}

\aclfinalcopy 

\title{When and Why Gating Helps Attention}

\author{Chanuka Algama \\
  Tulane University \\ 
  New Orleans, LA, USA \\
  \texttt{calgama@tulane.edu} \\
  }

\date{}

\begin{document}
\maketitle
\begin{abstract}

In this version of the work, we compare a G1 position output gate against a learned sink logit in decoder-only Transformers. Both mechanisms lower held-out loss, but G1, with 8,224 extra parameters, does not bring any meaningful gain over the sink with only just 32 at this scale of 4.3M parameters. However, behind this small difference, our explorations revealed useful behaviours of G1. Much of what its gates depend on is the identity of the current token, and the gates are not sparse. Interestingly, the cost of removing the gates (replacing them with their mean values) is largest for multi-token words and names, which are the instances the model often has to copy from context, and it is larger again for repeated words.

\end{abstract}

\section{Introduction}

Gating mechanisms are now a well-proven technique that has improved the performance of neural networks especially when it comes to next token prediction. Since softmax attention assigns weights that sum to one, a head has to distribute its attention across all available tokens. An output gate lets the model reduce that head's contribution when the information it retrieves is less useful or not useful at all.

\citep{qiu2026gated} shows that placing a sigmoid gate after scaled dot-product (SDPA) attention improved performance in large language models (especially in billion-parametered Transformers). They attributed this improvement mostly to the gate's ability to suppress parts of the attention output depending on the current input. \citep{wang2026abstention} studied a more simpler possiblity that perhaps much of the benefit comes from allowing a head to abstain, or reduce its contribution when it has little useful information to add. They also show that, adding a single learned logit per head for an attention option with a zero value recovered nearly all of the gain from gating. Despite these widespread adoption, and research, most recent work do not look into 1) How much does a small language model gain from learning a separate gate value for each head and token? And 2) which next-word predictions benefit most from that flexibility? Insufficient understanding on those aspects hinders assessing the overall impact of gating mechanisms, especially when various other architectural elements are involved.

In this ongoing work, we continually question behaviors of output gating in decoder-only Transformers. We train three otherwise identical 4.3M-parameter models that share the same transformer backbone, while differ only on 1) standard softmax attention, 2) a headwise sigmoid gate on each head's SDPA output (G1) following \citet{qiu2026gated}, and 3) a learned sink logit per head that lets a head abstain \citep{miller2023attention, openai2025gptoss}. Within each of the seed (three paired seeds), shared parameters and data order are identical across variants, so the attention mechanism is the only thing that differs. We find that both mechanisms lower held-out loss in every seed (0.012 nats/token for G1 and 0.014 for the sink), and G1 with 8,224 extra parameters does not bring a larger gain compared with the sink with just 32. Furthermore this small gain hides how much the trained G1 model relies on its gates. We Fixed every gate to its average value across seeds which raised loss by 0.29 nats/token, making the model behave far worse than the baseline, and gates copied from other stories cost 0.45 nats/token. Unlike the billion-parametered models investigated by \citet{qiu2026gated}, our gates are not sparse and none of our models forms a strong first token or general attention sink (0.2-2\% attention lands on the first token in every varient, while 1.2-3.6\% of attention send to nothing option by sink models).

We then examined the word level predictions across each mechanism. Eventhough G1 and the sink reach the same average loss, their behaviors around the word level have major differences. The sink's gain grows from the first to the second mention of the same word, while it's largest on the first subtoken of a repeated multi-token word (+0.16 nats, in every seed), which is exactly where the model has to decide which earlier word comes back. Furthermore, this gain needs the earlier mention to be at a reachable view. Once it leaves the tested 256-token window, gain drops to zero. Also across the two mechanisms, when an unrelated story comes before the current one in the context, name predictions are pulled strongly toward the earlier protagonist (6--7 nats of log-odds). The codebase is available at \url{https://github.com/ChanukaRavishan/gated_attention}

\section{Gated Attention Layer}

\subsection{Multi-Head Softmax Attention}

All the experiments conducted use pre-norm decoder blocks (layer normalization before self-attention). Let $\mathbf{h}_t \in \mathbb{R}^{d}$ be the hidden state at position $t$ and $\mathbf{x}_t = \mathrm{LN}(\mathbf{h}_t)$ the normalized input to the attention block. With $H$ no. of heads of size $d_h = d/H$, head $h$ maps every position to a query, key and value,

\begin{equation}
\label{eq:qkv}
\begin{gathered}
\mathbf{Q} = \mathbf{X} W_Q, \quad
\mathbf{K} = \mathbf{X} W_K, \quad
\mathbf{V} = \mathbf{X} W_V, \\
W_Q, W_K, W_V \in \mathbb{R}^{d \times d_h}.
\end{gathered}
\end{equation}

Under causal masking, the query at position $t$ scores every position $j \le t$ and normalizes the scores with a softmax,

\begin{equation}
\begin{gathered}
\ell_{tj} = \frac{\mathbf{Q} (\mathbf{K}_j)^{\top}}{\sqrt{d_h}}, \qquad
a_{tj} = \frac{\exp(\ell_{tj})}{\sum_{j \le t} \exp(\ell_{tj})}, \qquad \\
\mathbf{h}_t = \sum_{j \le t} a_{tj}\, \mathbf{V}_j .
\label{eq:sdpa}
\end{gathered}
\end{equation}

The $\mathbf{h}_t \in \mathbb{R}^{d_h}$ is the SDPA output of head $h$. The head outputs are concatenated and mixed by the output projection and splitting it into the row blocks that act on each head, the layer output becomes a sum of per-head contributions. Which is added back to the residual stream, $\mathbf{h}_t \leftarrow \mathbf{h}_t + \mathbf{y}_t$.
Two characteristics of this layer are important. First, the weights $a_{tj}$ are positive and sum to one, so $\mathbf{h}_t$ is always a weighted average of value vectors. Due to this, a head cannot stay silent and write nothing. At best it can put its weight on tokens whose values happen to be small. Second, apart from the attention weights, each head applies one linear map $W^h_V W^h_O$ of rank at most $d_h$ to the tokens it reads. \citet{qiu2026gated} argue that this low-rank linear path between the value and output projections is one place where a gate adds useful expressiveness \citep{vaswani2017attention, fu2025sliding, nam2026causal}.

\begin{figure}[t]
  \centering
  \includegraphics[width=0.76\linewidth]{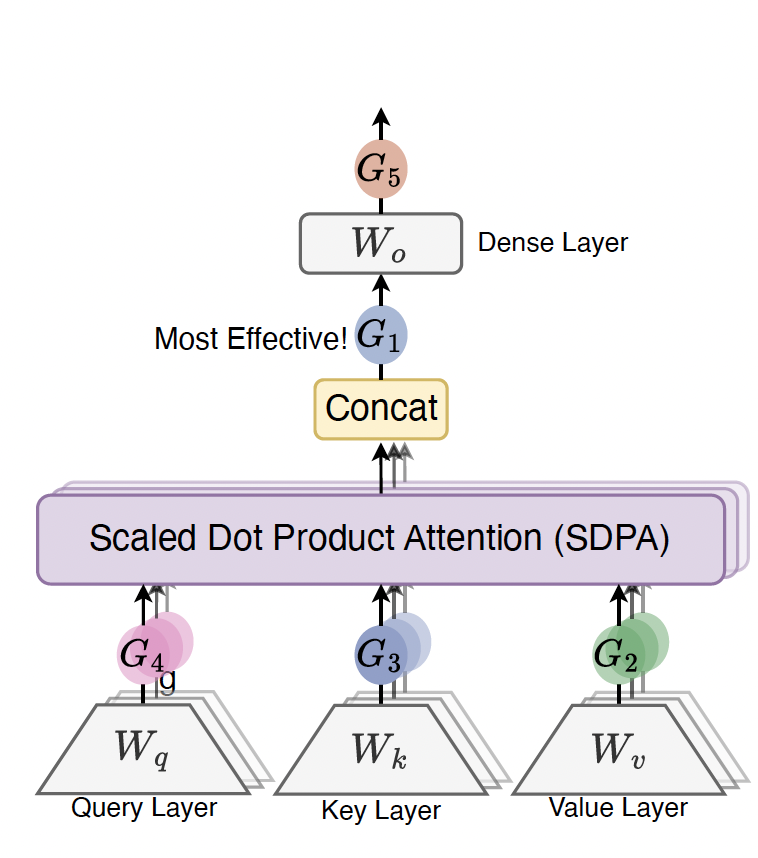}
  \caption{Positions where a gate can be inserted in a multi-head attention layer, (1) after the query, key and value projections (G4, G3, G2), (2) on each head's SDPA output before concatenation (G1), and (3) after the output projection $W_O$ (G5). In this version of our work we study G1, and the sink logit, Since \citet{qiu2026gated} found that this is the most effective position for gating.}
  \label{fig:gating_positions}
\end{figure}

\subsection{Where to Place a Gate}
\label{sec:positions}

A gate rescales some tensor $\mathbf{z}$ inside the layer by a score computed from an input $\mathbf{u}$,
\begin{equation}
\tilde{\mathbf{z}} = \mathbf{z} \odot \sigma(\mathbf{u} W_g + \mathbf{b}_g),
\label{eq:gate}
\end{equation}
where $\sigma$ is the sigmoid, so every score is in $(0,1)$ and the gate can only shrink what passes through it. According to \citet{qiu2026gated}, $\mathbf{u}$ is the pre-normalized hidden state $\mathbf{x}_t$, and $\mathbf{z}$ can sit at five positions (Figure~\ref{fig:gating_positions}), the query, key or value projections (G4, G3 and G2), the SDPA output of each head before concatenation (G1), or the layer output after $W_O$ (G5). Also the score can be elementwise, with one value per channel of $\mathbf{z}$, or headwise, with one scalar per head. In their 15B MoE experiments, gating at G1 gave the largest improvement, and gating at G5 doesnt have any contribution. Their explanation is that only G1 and G2 place a non-linearity between $W^h_V$ and $W^h_O$, while a gate after $W_O$ leaves that path linear.

\subsection{SDPA Output Gating (G1)}
\label{sec:g1}

According to \citet{qiu2026gated}, we gate the SDPA output, using the headwise form. So each head gets one scalar gate per token,
\begin{equation}
\begin{gathered}	
g^h_t = \sigma\!\left(\mathbf{x}_t \mathbf{w}^h + b^h\right), \qquad
\tilde{\mathbf{o}}^h_t = g^h_t\, \mathbf{o}^h_t, \qquad \\
\mathbf{y}_t = \sum_{h=1}^{H} g^h_t\, \mathbf{o}^h_t W^h_O,
\label{eq:g1}
\end{gathered}
\end{equation}
with $\mathbf{w}^h \in \mathbb{R}^{d}$ and $b^h \in \mathbb{R}$ learned separately for every head and layer. In their MoE experiments, headwise G1 came close to the elementwise version with a small fraction of its added parameters. For our models it adds $H(d+1) = 2{,}056$ parameters per layer, or 8,224 in total (0.19\% of the baseline). Importantly, how we interpret our results is with below four characteristics of Eq.~\eqref{eq:g1}.

\paragraph{Abstention.} As $g^h_t \to 0$, the head's contribution to $\mathbf{y}_t$ vanishes despite where the attention went. This gives each head the option of writing nothing, which Eq.~\eqref{eq:sdpa} does not have.

\paragraph{Query dependence.} The gate is computed only from $\mathbf{x}_t$ and does not see the K, V or attention weights. This decides how much a head should write for the current token. In the first layer, $\mathbf{x}_t$ is the normalized sum of the token and position embeddings, so the gate there can depend only on the current token and its position.

\paragraph{Non-linearity.} With the gate becoming $\mathbf{y}_t = \sum_h g^h_t \sum_{j \le t} a^h_{tj}\, \mathbf{x}_j (W^h_V W^h_O)$. The map from the tokens a head reads to what it writes is now scaled by a non-linear function of the current token.

\paragraph{Constant gates gets folded.} If a head's gate took the same value $c^h$ at every position, it could be absorbed into the output projection by replacing $W^h_O$ with $c^h W^h_O$. Therefore a G1 model with constant gates computes a function the baseline can also represent (setting every gate to one is the baseline layer exactly as it is). Whatever G1 gains has to come from gate values that change with the input.

\subsection{Abstention Through a Learned Sink Logit}
\label{sec:sink}

The sink variant keeps the head output ungated and changes the softmax. Each head gets a learned logit $s^h$ for an extra position whose value vector is zero \citep{miller2023attention, openai2025gptoss}:
\begin{equation}
\tilde{a}^h_{tj} = \frac{\exp(\ell^h_{tj})}{\exp(s^h) + \sum_{j' \le t} \exp(\ell^h_{tj'})},
\label{eq:sink}
\end{equation}
and $\tilde{\mathbf{o}}^h_t = \sum_{j \le t} \tilde{a}^h_{tj}\, \mathbf{v}^h_j$. Attention on real tokens can now sum to less than one, so a head can abstain by putting its weight on the extra position (imaginary). \citet{miller2023attention} fixed $s^h = 0$. We learn it per head and layer as in gpt-oss \citep{openai2025gptoss}, which adds 32 parameters.

With $Z^h_t = \sum_{j \le t} \exp(\ell^h_{tj})$, the sink output can be rewritten as
\begin{equation}
\tilde{\mathbf{o}}^h_t = \frac{Z^h_t}{Z^h_t + e^{s^h}}\, \mathbf{o}^h_t = \sigma\!\left(\log Z^h_t - s^h\right) \mathbf{o}^h_t ,
\label{eq:sink_gate}
\end{equation}
so it is also a headwise gate on the SDPA output.

\begin{table}[t]
\centering
\small
\begin{tabular}{lcr}
\toprule
Variant & Gate on $\mathbf{o}^h_t$ & Added params \\
\midrule
Baseline & $1$ & 0 \\
G1       & $\sigma(\mathbf{x}_t \mathbf{w}^h + b^h)$ & 8,224 \\
Sink     & $\sigma(\log Z^h_t - s^h)$ & 32 \\
\bottomrule
\end{tabular}
\caption{The three variants written as a headwise gate on the SDPA output.}
\label{tab:variants}
\end{table}

\section{Experimental Setup}
\label{sec:setup}

\paragraph{Data.} We train and evaluate on TinyStories \citep{eldan2023tinystories}. From the official splits we used 123,963 training stories (a seeded random sample, 28.3M tokens) and 1,500 validation stories (for checkpoint selection), 1500 calib stories (calculating gate means) and 4000 eval stories (0.84M target tokens). A byte-level BPE tokenizer with a 4,096-token vocabulary (including EOS and PAD) is fit on 50,000 training stories only.

Training stories are shuffled once and packed as \texttt{EOS}~$s_1$~\texttt{EOS}~$s_2 \ldots$ into 110,668 blocks of 257 tokens. We do not mask attention at story boundaries, so tokens of one story can attend to the story before it. Held-out stories are scored, as \texttt{EOS} followed by the story. Stories longer than the 256-token context are scored with sliding windows (stride 128), so each token is scored exactly once.

\begin{table*}[t]
\centering\small
\resizebox{\textwidth}{!}{\input{tables/main_table.tex}}
\caption{\label{tab:main} Held-out performance on the eval split (0.83M target tokens) for each variant and paired seed. Loss is in nats/token and PPL $=\exp(\text{loss})$. $\Delta$ is the paired difference from the same-seed baseline on identical tokens (negative = better).}
\end{table*}

\begin{figure}[t]
\centering
\includegraphics[width=\columnwidth]{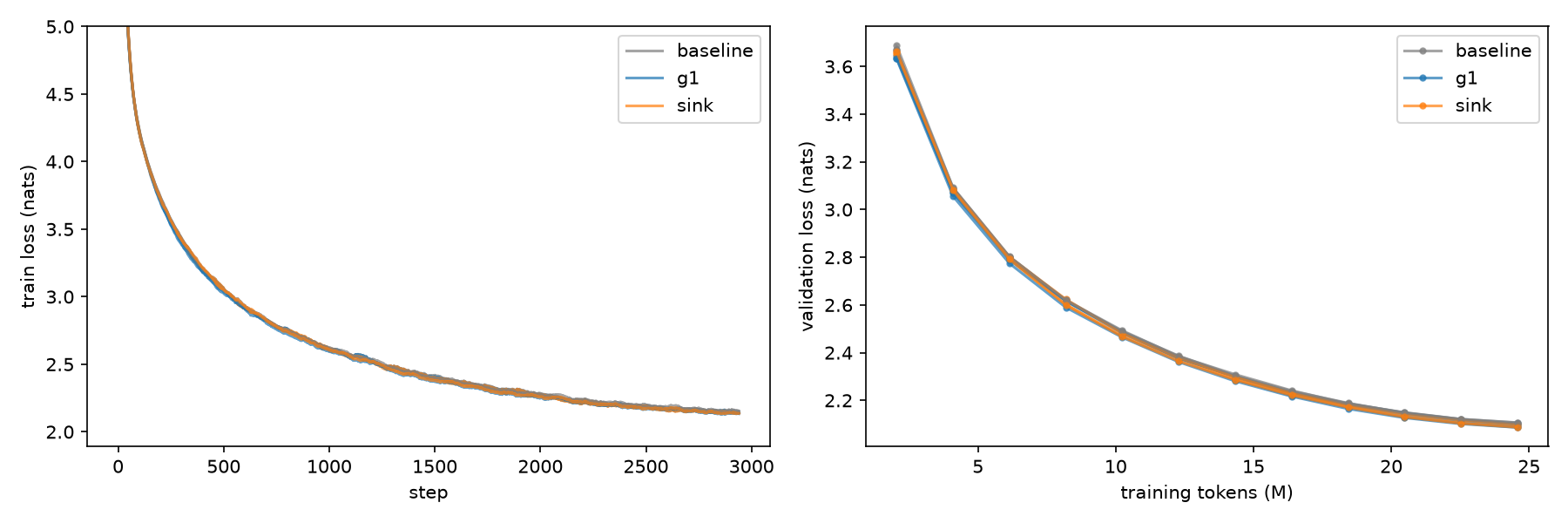}
\caption{\label{fig:curves} Training loss (left) and validation loss (right) for all nine models. The curves are still going down at our final checkpoint.}
\end{figure}

\paragraph{Models.} All three variants share one decoder-only Transformer backbone with 4 layers, $d=256$, 8 heads of size $d_h=32$, a GELU feed-forward layer of width $4d$, learned position embeddings, a final layer norm, and a 256-token context. The baseline has about 4.3M parameters. G1 and the sink change only the attention computation, adding 8,224 (0.19\%) and 32 parameters respectively (Table~\ref{tab:variants}). 

\paragraph{Training.} We use AdamW (learning rate $10^{-3}$, $\beta=(0.9, 0.95)$, weight decay 0.1 on weight matrices) with 150 warm-up steps followed by cosine decay to 10\% of the peak rate. Each model trains for 3,000 steps on batches of $32 \times 256$ tokens, 24.6M tokens in total, which is less than one pass over the training set. We use three paired seeds. Within a seed, every shared parameter starts from the same value in all three variants, the variant-only parameters ($\mathbf{w}^h$, $b^h$, $s^h$) come from a separate seed. Validation loss is computed every 250 steps and the best checkpoint is kept, which turned out to be the final one (step 3,000) for all nine models.

\paragraph{Diagnostic sets.} For the word-level and carry-over analyses, we build three fixed sets from the eval stories. (1) A word-occurrence table of all 650,682 eval words. Each entry stores the word's subtoken span (the leading space belongs to the first subtoken), whether it is a first mention or a repeat, the distance in words to its previous mention, and whether that mention was still inside the context window. (2) 2,000 natural pairs \texttt{EOS}~A~\texttt{EOS}~B of unrelated eval stories, where A has 64--222 tokens and B is cut to its first 32 tokens. (3) 2,348 controlled name-swap pairs. Each combines one of five short A templates, written once with each of two protagonist names (e.g.\ \textit{Lily} vs.\ \textit{Emma}), with one of four B templates about a third character. Each B template stops where a name is a likely next word.


\section{Results}

\subsection{Held-out Loss}

Table~\ref{tab:main} gives the held-out loss for every variant and seed. Both mechanisms beat the same-seed baseline in all three seeds. On average the loss reduction is 0.012 for G1 and 0.014 for the sink, or a perplexity drop from 8.08 to 7.99 and 7.97.

The spread between seeds (0.004 to 0.021 for G1) is several times wider than all single intervals. Therefore the number of training runs is what limits how finely we can compare the two mechanisms (effects more than the size of the eval set). What we can say from that is that G1, with 8,224 extra parameters, does not do better than a mechanism with only 32 extra parameters. Also, validation loss was still going down at step 3,000 for all nine models (Figure~\ref{fig:curves}), so these comparisons hold only for our fixed training budget.

\begin{figure*}[!t]
\centering
\includegraphics[width=0.95\textwidth]{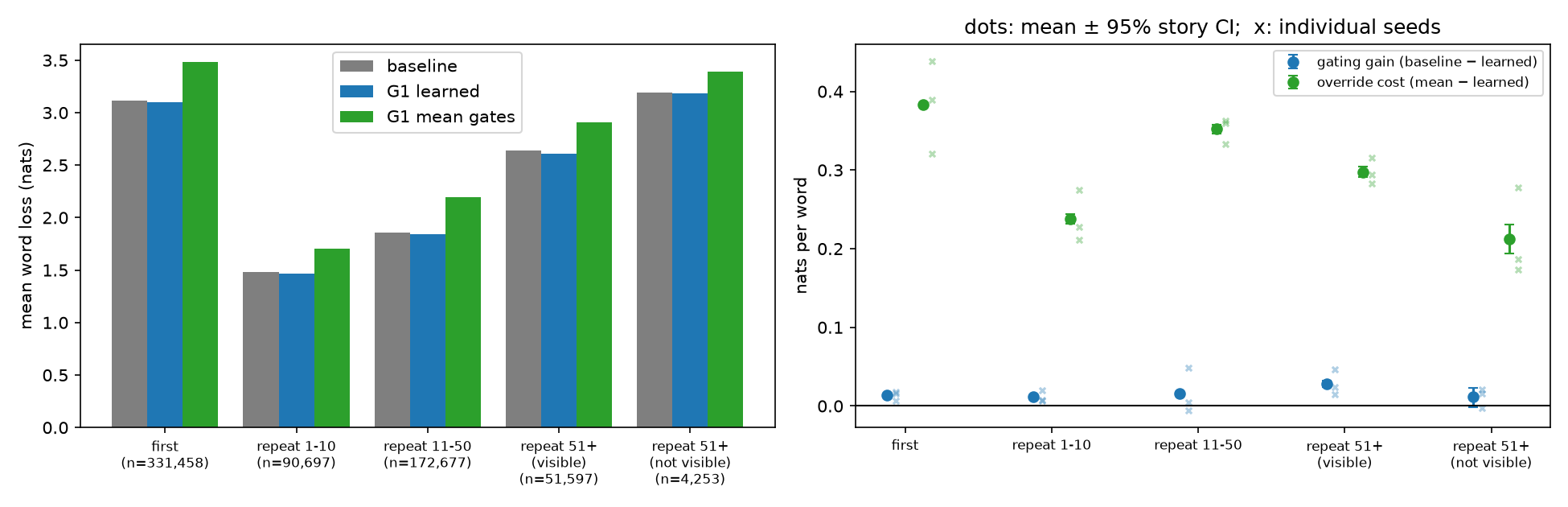}
\caption{\label{fig:words} Left: mean word loss by category. Right: gating gain and override cost.}
\end{figure*}

\subsection{How Much Does G1 Rely on Its Gates?}
\label{sec:dependence}

\begin{figure}[t]
\centering
\includegraphics[width=\columnwidth]{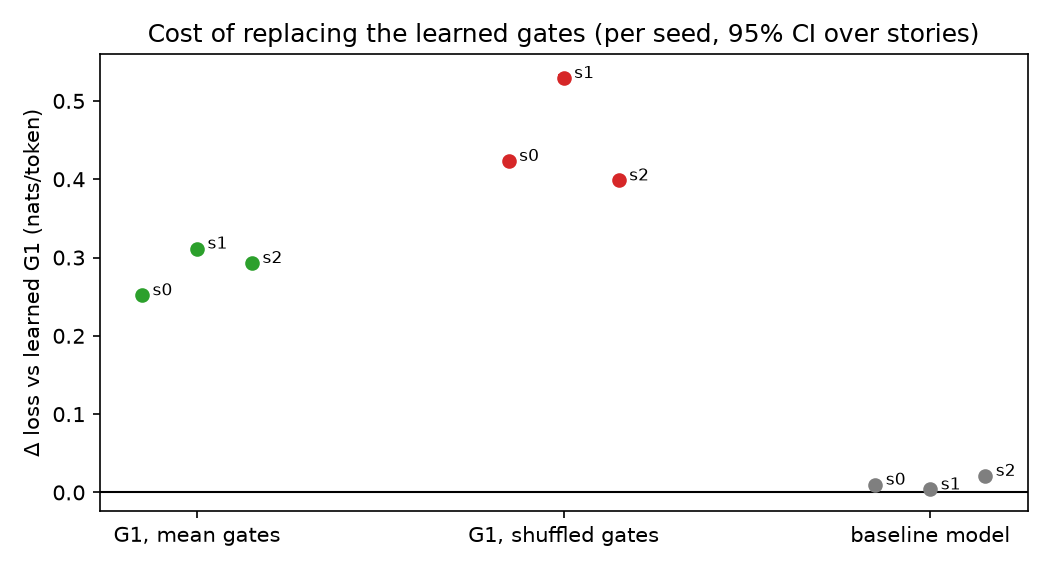}
\caption{\label{fig:override} Cost of replacing the learned G1 gates in each seed, next to the baseline model.}
\end{figure}

These very small nats/token gain does not tell us anything about the behavior of the trained G1 around its gates. Therefore, we kept each trained G1 model fixed and rescored the same eval tokens with its gates replaced (Table~\ref{tab:override}, Figure~\ref{fig:override}). Then setting every gate to its mean on the calibration stories, raised the loss, which left the model worse than the baseline. Gates copied from a different story at the same positions made the models even more (0.40 to 0.53, over three random donor assignments with no story donating to itself). So the gate values carry information about the specific input, and wrong gates do more damage than constant ones.


\paragraph{What the gates depend on.} Replacing each gate by its calibration mean (for the current input token) does most of the damage control in seeds 0 and 1 (cost 0.04 and 0.08), but less of it in seed 2 (0.21). Means by position help much less. A large part of what G1 learned thus works like a per-token, per-head rescaling of the attention output (type of non-linearity the baseline doesnt have).

\paragraph{Which words lose most.} The cost of mean gates is not spread evenly over words (Figure~\ref{fig:words}). We joined the 650,682-word occurrence table with the losses across baseline, G1 and mean-gated G1. The override cost is then mean-G1 loss minus learned-G1 loss. Within the same word type, a repeat is worse 0.37 nats/word more than a first mention (95\% CI [0.33, 0.41]). Capitalized words that do not start a sentence, which are mostly character names, have the highest costs (0.95 as first mentions and 1.24 as repeats). Multi-token words are also hit hard (1.0 to 1.8, against 0.19 to 0.34 for single-token words). Examples from seed 0 explains this, G1 completes a rare multi-token word or a name from context (\textit{It was a woodpecker. The} $\to$ \textit{woodpecker}; \textit{\ldots helped} $\to$ \textit{Tori}). The trained network depends on its gates most for repeated words, names and long words, and least for function words.

\begin{figure}[t]
\centering
\includegraphics[width=\columnwidth]{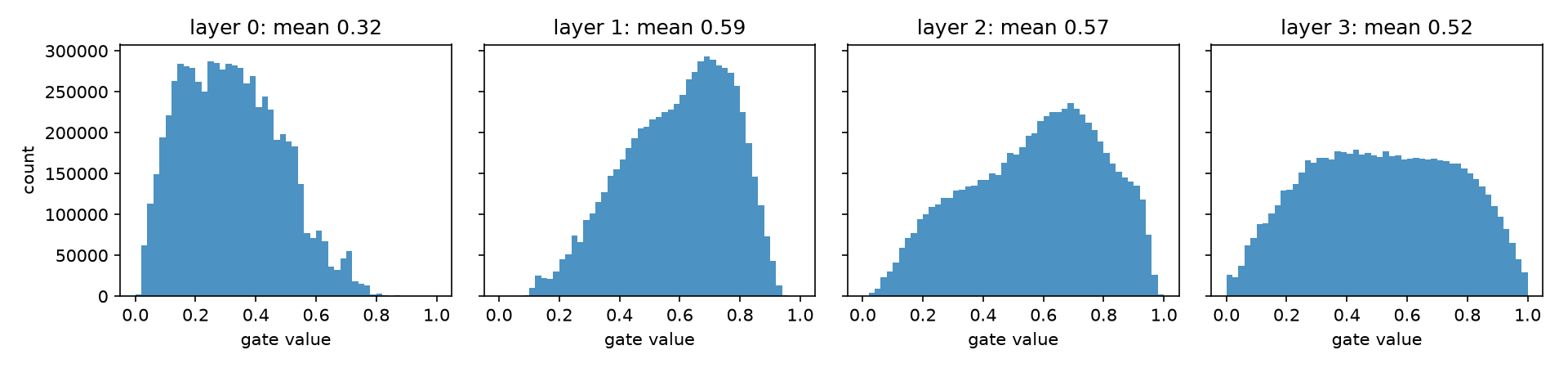}
\caption{\label{fig:hist} Learned gate values on the eval split by layer (seed 0).}
\end{figure}

\paragraph{Gate values and attention sinks.} The gates are not sparse and layer means are between 0.31 and 0.62, and only 0.2\% to 10\% of gate values fall below 0.1 (Table~\ref{tab:gatestats}, Figure~\ref{fig:hist}), unlike the strongly sparse gates \citep{qiu2026gated} showed for large models in their paper. We also find no attention sink for gating to remove. In every variant, queries put less than 2\% of their attention on the initial EOS token, and the sink model sends only 1.5\% to 3.2\% of its attention to the zero-value option (Table~\ref{tab:sink}).

\begin{table}[t]
\centering\small
\resizebox{\columnwidth}{!}{\input{tables/gate_override_extras_table.tex}}
\caption{\label{tab:override} Increase in G1's eval loss (nats/token) when its learned gates are replaced, relative to the same model with learned gates. For comparison, the baseline is worse than learned G1.}
\end{table}

\begin{table}[t]
\centering\small
\input{tables/gate_stats_table.tex}
\caption{\label{tab:gatestats} Learned G1 gate statistics on the eval split, averaged over heads and seeds.}
\end{table}

\begin{table}[t]
\centering\small
\input{tables/attention_sink_table.tex}
\caption{\label{tab:sink} Mean attention weight on the initial EOS (position 0) for queries at positions $\ge16$, by layer (3 seeds, 200 eval stories). The last row is the mass the sink model puts on its zero-value option.}
\end{table}

\subsection{Which Predictions Improve?}

Section~\ref{sec:dependence} asked how much G1 depends on its gates. Here we explore, for both mechanisms, which predictions they actually improve. The gain of G1 or the sink is the baseline loss minus the model's loss on the same target, averaged over the three seeds (positive = better). Also these are computed against the same-seed.

\paragraph{Word classes.} We build a name lexicon on the training stories. A word type counts as a name if it occurs at least 20 times mid-sentence and is capitalized in at least 90\% of those uses, which leaves 442 types. Manual work had to put into remove days, titles, and holidays from those lists. Function words are a fixed list of 92 types (articles, pronouns, prepositions, auxiliaries and said, and every other word is a content word. A word is multi-token if the tokenizer splits it, with its leading space, into two or more subtokens.

\paragraph{Long words and names gain the most.} The two mechanisms have the same average gain, but they get it from different words/behaviors. Multi-token content words gain most, +0.059 for G1 and +0.116 for the sink. Part of this is only because long words contain more predictions. Per subtoken, G1's gain on multi-token content words (0.024) is close to its gain on single-token ones (0.017). Function words gain little but steadily, and G1's +0.010 on them is positive in every seed.

\paragraph{The sink gains more on a second mention} G1's gain looks largest for distant repeats whose earlier occurrence is still visible, and it is not significant for the 4,253 distant repeats whose earlier occurrence has scrolled out of the window. These categories contain different words. Comparing the same word type as a repeat and as a first mention removes the difference. For a stricter test, we paired the first and second mention of the same word in the same story (107,098 pairs, earlier mention visible), so each word is compared with itself (Table~\ref{tab:mention}). From the first to the second mention, the sink's gain grows by +0.026 nats/word (95\% CI [+0.023, +0.029], all seeds) and by +0.052 for content words. G1's gain stays flat (+0.003 [$-0.000$, +0.006], seeds disagree in sign). We therefore find no evidence that G1 helps repeated words in particular, while the sink clearly does.

\begin{table}[t]
\centering\small
\resizebox{\columnwidth}{!}{\input{tables/explore_mention_table.tex}}
\caption{\label{tab:mention} Change in gain from the first to the second mention of the same word in the same story (nats/word).}
\end{table}

\begin{figure*}[t]
\centering
\includegraphics[width=0.95\textwidth]{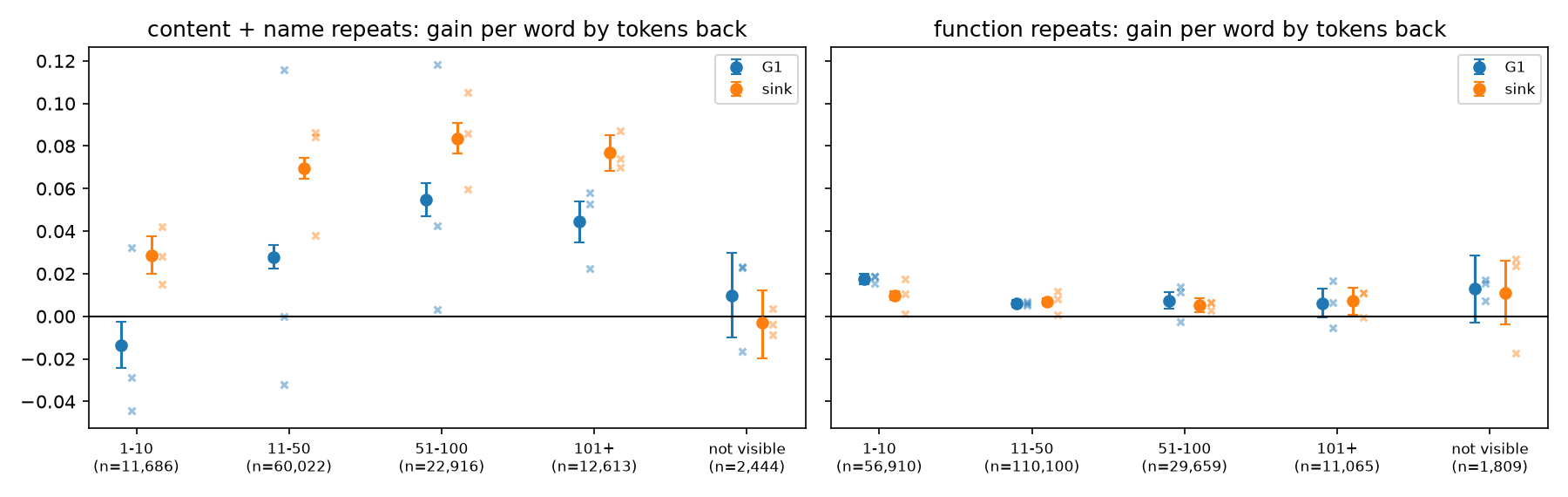}
\caption{\label{fig:distance} Gain per word for repeated words, by distance in tokens to the previous mention of the same word. ``Not visible'' means that mention was outside the scoring window.}
\end{figure*}

\paragraph{Gains on repeated words prefer the earlier mention to hover (within context window).} For repeated content words and names, both gains grow with the distance in tokens to the previous mention and peak at 51--100 tokens back (Figure~\ref{fig:distance}). Once the previous mention has left the 256-token window, both gains are indistinguishable from zero. The gain on repeats comes from retrieving the earlier mention through attention, not from the model knowing the word better.

\begin{figure*}[t]
\centering
\includegraphics[width=0.95\textwidth]{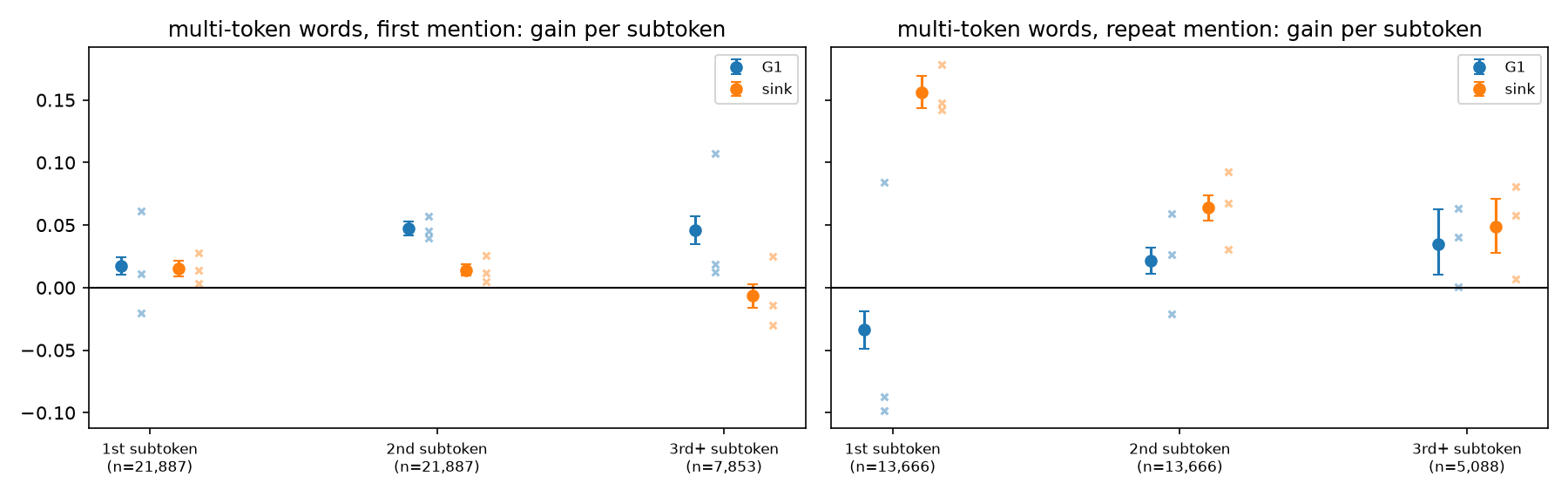}
\caption{\label{fig:subtoken} Gain per subtoken of multi-token words, for first mentions (left) and repeats (right).}
\end{figure*}

\paragraph{The sink mostly recalls words.} In a multi-token word, the first subtoken has to decide which word comes next and the next subtokens has to finish it. We get a more clear picture about the behaviour of the two mechanisms when we split the gain by subtoken (Figure~\ref{fig:subtoken}). On first mentions, G1 gains mainly on the continuation subtokens (+0.047 [+0.042, +0.053] on the second subtoken, all seeds) and much less on the first (+0.017). On repeated words, the sink gains +0.156 [+0.143, +0.169] on the first subtoken in every seed, so it is better at recalling which earlier word comes back. The sink's gate opens when the query strongly matches something in context, which is exactly what recalling an earlier word needs.

\paragraph{The gain on Rare words are the high.} Within the same token length and mention type (excluding function words), words that are rarer in the training data gains much more than others. The largest effects are G1 on rare multi-token first mentions (+0.17 and +0.23 nats/word for types seen 1--10 and 11--100 times in training, against $-0.01$ for types seen over 10,000 times).



\subsection{Carry-over Between Stories}
\label{sec:carry}

We pack training stories without masking attention across story boundaries, so a model can still attend to story A while predicting the next word in story B. To test whether A's protagonist influences name predictions in B, we use 2,348 matched prompt pairs. Each pair keeps B fixed and changes only the name of A's protagonist (e.g., Lily or Emma). At a point in B where a name is likely, we measure how much the swap changes the log-odds of predicting Lily versus Emma.

\begin{figure*}[t]
\centering
\includegraphics[width=0.9\textwidth]{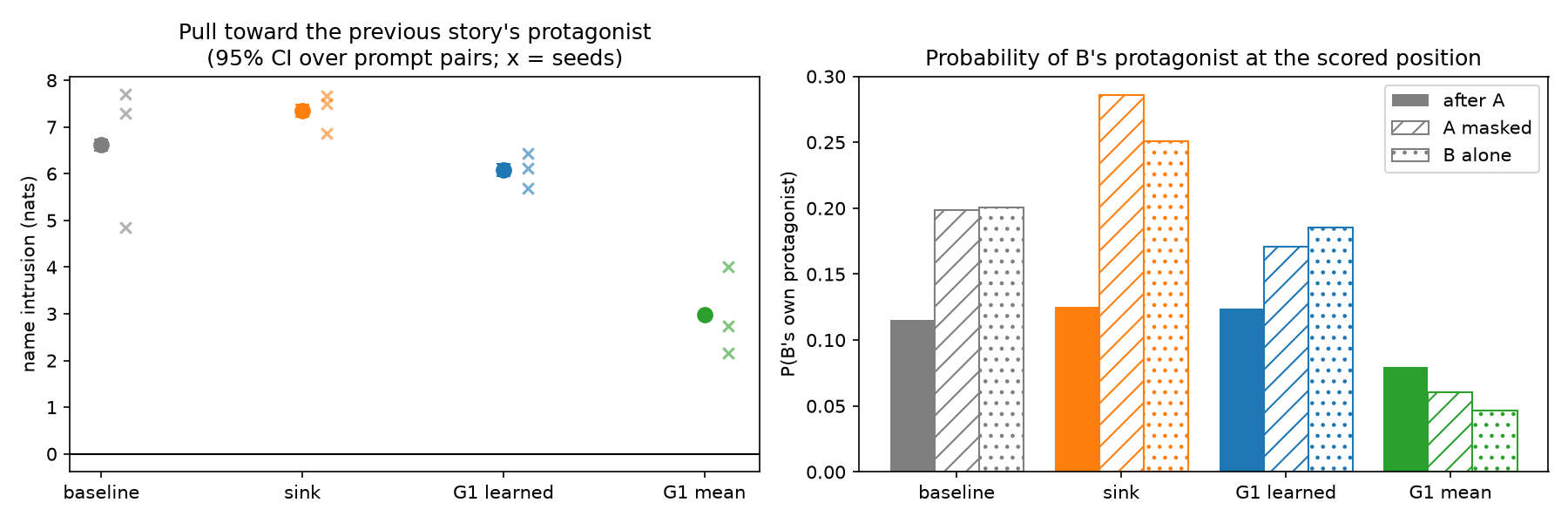}
\caption{\label{fig:names} Left: name intrusion per model. Right: probability of B's own protagonist after A, with A masked, and with B alone.}
\end{figure*}

Figure~\ref{fig:names} (left) shows that all three models favor the name used in A. Mean intrusion was 6.61 nats for the baseline, 7.35 for the sink, and 6.08 for learned G1. Learned G1 showed less intrusion than the baseline in two of the three seeds. Replacing G1's learned gates with their calibration means reduced intrusion to 2.97 nats.

The right panel shows how often the models predict B's own protagonist, measured by the probability they assign to that name. For the baseline, sink, and learned G1, this probability was about 12\% when B followed A. It rose to 17--29\% when attention to A was masked and to 19--25\% when B was scored alone. G1 with mean gates assigned the lowest probability to B's protagonist in every condition (5--8\%). Its lower intrusion therefore came with weaker predictions of B's own protagonist.

\section{Conclusions}
\label{sec:conclusions}

We compared a headwise output gate (G1) and a learned sink logit against standard softmax attention in 4.3M-parameter decoder-only Transformers. Both mechanisms lower held-out loss compared to the baseline but by a small margin, and G1 with 8,224 extra parameters does no better than the sink with 32. However, this small gain hides how much the trained G1 model depends on its gates. Replacing them with their mean values costs 0.25 to 0.31 nats/token, and much of that dependence follows the identity of the current token. At the word level, the sink helps most when recalling a word that is already in context, while G1 helps most when finishing multi-token words and predicting repeated names. Neither mechanism reduces the pull toward the previous story's protagonist across a story boundary. This is a working paper, in the next iterations we gonna examine other gating positions and training configurations especially on Billion parameter models.

\bibliography{references}
\bibliographystyle{acl_natbib}

\end{document}

%% file: tables/main_table.tex
\begin{tabular}{llrrrrl}
\toprule
Variant & Seed & Params & Val loss & Eval loss & Eval PPL & $\Delta$ vs baseline [95\% CI] \\
\midrule
Baseline & 0 & 4,273,664 & 2.102 & 2.086 & 8.06 & -- \\
Baseline & 1 & 4,273,664 & 2.107 & 2.091 & 8.09 & -- \\
Baseline & 2 & 4,273,664 & 2.106 & 2.091 & 8.09 & -- \\
\textit{mean} &  &  & 2.105 & 2.090 & 8.08 & -- \\
\midrule
G1 (headwise gate) & 0 & 4,281,888 & 2.095 & 2.077 & 7.98 & -0.010 [-0.011, -0.008] \\
G1 (headwise gate) & 1 & 4,281,888 & 2.101 & 2.087 & 8.06 & -0.004 [-0.005, -0.002] \\
G1 (headwise gate) & 2 & 4,281,888 & 2.087 & 2.070 & 7.92 & -0.021 [-0.023, -0.020] \\
\textit{mean} &  &  & 2.094 & 2.078 & 7.99 & -0.012 \\
\midrule
Sink logit & 0 & 4,273,696 & 2.087 & 2.071 & 7.93 & -0.016 [-0.017, -0.015] \\
Sink logit & 1 & 4,273,696 & 2.100 & 2.084 & 8.04 & -0.007 [-0.008, -0.005] \\
Sink logit & 2 & 4,273,696 & 2.088 & 2.073 & 7.95 & -0.018 [-0.020, -0.017] \\
\textit{mean} &  &  & 2.092 & 2.076 & 7.97 & -0.014 \\
\bottomrule
\end{tabular}

%% file: tables/gate_override_extras_table.tex
\begin{tabular}{lrrrr}
\toprule
Gates replaced by & seed 0 & seed 1 & seed 2 & mean \\
\midrule
mean & +0.252 & +0.311 & +0.293 & +0.285 \\
token mean & +0.041 & +0.083 & +0.209 & +0.111 \\
position mean & +0.198 & +0.256 & +0.203 & +0.219 \\
shuffled & +0.423 & +0.529 & +0.399 & +0.450 \\
layer 0 $\rightarrow$ mean & +0.138 & +0.182 & +0.102 & +0.141 \\
layer 1 $\rightarrow$ mean & +0.016 & +0.022 & +0.090 & +0.043 \\
layer 2 $\rightarrow$ mean & +0.026 & +0.023 & +0.019 & +0.023 \\
layer 3 $\rightarrow$ mean & +0.024 & +0.025 & +0.038 & +0.029 \\
\bottomrule
\end{tabular}

%% file: tables/gate_stats_table.tex
\begin{tabular}{lrrr}
\toprule
Layer & mean gate & std over tokens & frac $<0.1$ \\
\midrule
0 & 0.308 & 0.148 & 0.102 \\
1 & 0.618 & 0.156 & 0.002 \\
2 & 0.590 & 0.180 & 0.004 \\
3 & 0.530 & 0.211 & 0.034 \\
\bottomrule
\end{tabular}

%% file: tables/attention_sink_table.tex
\begin{tabular}{lrrrr}
\toprule
Model & L0 & L1 & L2 & L3 \\
\midrule
baseline & 0.012 & 0.012 & 0.004 & 0.009 \\
g1 & 0.014 & 0.008 & 0.004 & 0.008 \\
sink & 0.015 & 0.011 & 0.007 & 0.018 \\
sink (phantom) & 0.032 & 0.025 & 0.015 & 0.029 \\
\bottomrule
\end{tabular}

%% file: tables/explore_mention_table.tex
\begin{tabular}{lrlclc}
\toprule
Words & Pairs & G1: 2nd $-$ 1st & seeds & Sink: 2nd $-$ 1st & seeds \\
\midrule
name & 3,434 & -0.018 [-0.038, +0.003] & 1/3 & +0.070 [+0.052, +0.088] & 2/3 \\
content & 47,154 & +0.012 [+0.006, +0.017] & 2/3 & +0.052 [+0.047, +0.057] & 3/3 \\
function & 56,510 & -0.004 [-0.007, -0.000] & 3/3 & +0.002 [-0.001, +0.005] & 3/3 \\
all & 107,098 & +0.003 [-0.000, +0.006] & 1/3 & +0.026 [+0.023, +0.029] & 3/3 \\
\bottomrule
\end{tabular}

%% file: references.bib
@article{qiu2026gated,
  title={Gated attention for large language models: Non-linearity, sparsity, and attention-sink-free},
  author={Qiu, Zihan and Wang, Zekun and Zheng, Bo and Huang, Zeyu and Wen, Kaiyue and Yang, Songlin and Men, Rui and Yu, Le and Huang, Fei and Huang, Suozhi and others},
  journal={Advances in Neural Information Processing Systems},
  volume={38},
  pages={100092--100118},
  year={2026}
}

@article{wang2026abstention,
  title={Abstention and noise filtering: Two missing primitives of softmax attention},
  author={Wang, Richard Zhe},
  journal={arXiv preprint arXiv:2609.22005},
  year={2026}
}

@article{eldan2023tinystories,
  title={Tinystories: How small can language models be and still speak coherent english?},
  author={Eldan, Ronen and Li, Yuanzhi},
  journal={arXiv preprint arXiv:2305.07759},
  year={2023}
}

@misc{miller2023attention,
  author       = {Evan Miller},
  title        = {Attention Is Off By One},
  year         = {2023},
  howpublished = {\url{https://www.evanmiller.org/attention-is-off-by-one.html}},
  note         = {Blog post}
}

@misc{openai2025gptoss,
  author        = {{OpenAI}},
  title         = {{gpt-oss-120b \& gpt-oss-20b} Model Card},
  year          = {2025},
  eprint        = {2508.10925},
  archivePrefix = {arXiv},
  primaryClass  = {cs.CL},
  url           = {https://arxiv.org/abs/2508.10925}
}

@article{vaswani2017attention,
  title={Attention is all you need},
  author={Vaswani, Ashish},
  journal={arXiv preprint arXiv:1706.03762},
  year={2017}
}

@article{fu2025sliding,
  title={Sliding window attention training for efficient large language models},
  author={Fu, Zichuan and Song, Wentao and Wang, Yejing and Wu, Xian and Zheng, Yefeng and Zhang, Yingying and Xu, Derong and Wei, Xuetao and Xu, Tong and Zhao, Xiangyu},
  journal={arXiv preprint arXiv:2502.18845},
  year={2025}
}

@article{nam2026causal,
  title={Causal head gating: A framework for interpreting roles of attention heads in transformers},
  author={Nam, Andrew and Conklin, Henry and Yang, Yukang and Griffiths, Tom and Cohen, Jonathan D and Leslie, Sarah-Jane},
  journal={Advances in Neural Information Processing Systems},
  volume={38},
  pages={115609--115631},
  year={2026}
}
